\pdfoutput=1
\documentclass{l4dc2027}
\usepackage{times}
\usepackage{amsmath,amssymb}
\usepackage{graphicx,booktabs,array}
\usepackage{xcolor}
\usepackage{algorithm}
\usepackage{placeins}
\newcommand{\R}{\mathbb{R}}

\newcommand{\placeholder}[2]{%
  \begingroup\setlength{\fboxsep}{7pt}\color{red}%
  \fbox{\parbox[c][#1][c]{0.93\linewidth}{\centering #2}}%
  \endgroup}
\newcommand{\resultfigure}[3]{%
  \IfFileExists{#1}{\includegraphics[width=#2\linewidth]{#1}}%
  {\placeholder{#3}{Result figure unavailable in this source bundle.\\
  Insert \texttt{\detokenize{#1}} from the existing project.}}}

\title[ReKAP: Residual Koopman Adaptation]{%
ReKAP: Residual Koopman Adaptation\\
of Pretrained World Models}

\author{%
  \Name{Yinhong Qin} \Email{yinhonq@clemson.edu}\\
  \addr Department of Electrical and Computer Engineering, Clemson University
  \AND
  \Name{Sriram S. K. S. Narayanan} \Email{sriramk@clemson.edu}\\
  \addr Department of Mechanical Engineering, Clemson University
  \AND
  \Name{Umesh Vaidya} \Email{uvaidya@clemson.edu}\\
  \addr Department of Mechanical Engineering, Clemson University
  \AND
  \Name{Luyang Zhao} \Email{luyangz@clemson.edu}\\
  \addr Department of Electrical and Computer Engineering, Clemson University
}

\jmlrvolume{}
\jmlryear{2026}
\jmlrproceedings{}{}
\begin{document}
\maketitle

\begin{abstract}
A pretrained world model can become inaccurate when a robot changes policy,
encounters new terrain, or carries an unknown load. Retraining the world model can be costly, raising two research questions: when is lightweight online correction sufficient to adapt a pretrained world model, and when does improved prediction translate into better robot performance? To explore these questions, we introduce a compact
error-feedback predictor that is fitted by ridge regression and adapted using
recursive least squares, with corrected states fed back into the model's recurrent history.
Our experiments first evaluate the effectiveness of online correction for quadruped locomotion.
On simulated ANYmal D and Unitree Go1, affine correction reduces the cumulative squared base-state error over 50-step forecasts by 62\% and
49\% respectively under a held-out policy.
However, the benefits of correction are not universal. Under friction shifts, gains depend on the robot and prediction horizon; terrain changes
can make correction harmful at longer horizons. Nonlinear polynomial, RBF,
and Koopman-autoencoder dictionaries do not consistently improve on affine
correction, whereas access to the world model's hidden state improves
prediction. 
Beyond forecasting accuracy, we further investigate whether correction improves downstream planning and policy adaptation. In Franka FR3 planning, correction reduces the number of unsafe plans accepted under an unknown payload, with the greatest closed-loop benefits under compliant control or slower replanning. For policy adaptation,
polynomial correction improves ANYmal return with a frozen model and
24-step imagination, but retraining or longer imagination reduces its
additional benefit. These results identify useful operating conditions for
online correction and distinguish improved forecasting from improved control.
\end{abstract}

\section{Introduction}
\label{sec:intro}
Learned world models support planning and policy optimization by generating
predicted robot trajectories. Recurrent models such as Robotic World Model
(RWM) and DreamerV3 make this approach practical for complex dynamics
\citep{li2025rwm,hafner2023dreamerv3}. Their predictions, however, depend on
the data used to train them. A new policy, reduced friction, changed terrain,
or an unknown payload can introduce errors that accumulate during imagined rollouts.
 
Updating the world model is a natural response, but may require access to its
weights, gradient computation, and additional training. We consider the
complementary setting in which the model's weights remain frozen and a
small corrector adapts from measured prediction errors. This raises two research questions: \emph{when is online correction sufficient to improve forecasting with a frozen world model, and when do these improvements translate into better downstream robot performance?}

\begin{figure}[t]
\centering
\includegraphics[width=0.95\linewidth]{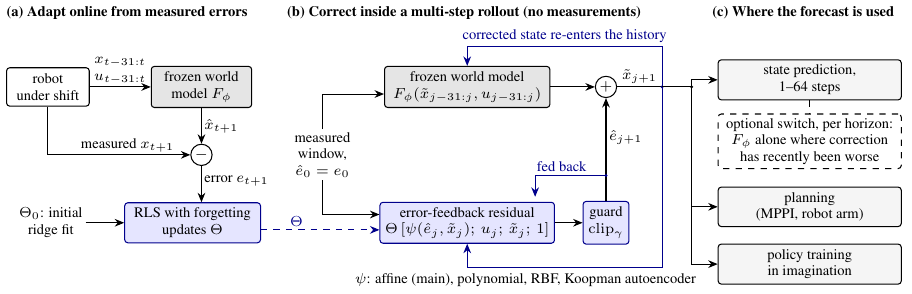}
\caption{Overview. (a)~RLS updates the residual weights $\Theta$ online from
measured one-step errors of the frozen world model. (b)~In a rollout the
residual predicts the next error from its last prediction, the corrected state
and the action; the guarded correction re-enters the model's history
(Eq.~\eqref{eq:correction}). (c)~Uses (Secs.~\ref{sec:pred}--\ref{sec:policy});
the switch is tested offline only.}
\label{fig:overview}
\end{figure}

Our corrector (Fig.~\ref{fig:overview}) predicts the next one-step error
from the previous error, state, and action. Its coefficients are updated by recursive least squares
(RLS). During an imagined rollout, predicted errors feed the corrector and
corrected states re-enter the world model's history. We compare affine,
polynomial, radial basis function (RBF), and learned Koopman dictionaries,
then vary what the corrector can access: the model's inputs and outputs,
its hidden features, or its gradients.
Main-text quadruped results use RWM; the manipulator study uses an MLP
world model. The corrector uses only states, actions and measured errors,
but needs a path that feeds corrected states back into the model. On
DreamerV3, re-encoding them into the latent provides it and the correction
helps, although the corrected models stay less accurate than RWM
(App.~\ref{app:dreamer}).

\paragraph{Main contributions.}
\begin{enumerate}
    \item \textbf{ A common correction interface.}
    We formulate a causal error-feedback corrector for recurrent world models,
    with fixed dictionaries and online linear updates, evaluated on RWM and
    extended to DreamerV3 in App.~\ref{app:dreamer}.
    \item \textbf{An empirical map of correctability.}
    Across two quadrupeds, policy and dynamics shifts, and 1--64-step forecasts,
    we measure when correction helps, when it fails, and how representation and
    model access change the result.
    \item \textbf{Downstream tests with explicit alternatives.}
    Manipulator planning and PPO adaptation separate prediction from control
    gains, against bias correction, model retraining, and longer imagination.
    Over 2,560 evaluation episodes per method (five seeds), training with the
    correction lowers the fall rate by 38\% and 54\% relative to training in the
    frozen model on ANYmal at $\mu=0.3$ and $0.5$, and by 23\% on Go1
    (Fig.~\ref{fig:sim}).
\end{enumerate}
This work extends our non-archival CoRL 2026 workshop paper
\citep{qin2026correctable} with a common
fed-back estimator, more representations, model families and baselines,
and downstream studies.

\section{Related work}
\label{sec:related}
\paragraph{World models and model-based control.}
Learned dynamics models support planning and policy optimization, from Dyna
and PILCO to probabilistic ensembles and MBPO
\citep{sutton1991dyna,deisenroth2011pilco,chua2018pets,janner2019mbpo}.
Recurrent and latent world models learn behaviors in imagination
\citep{ha2018worldmodels,hafner2019planet,hafner2020dreamer,hafner2023dreamerv3,hansen2024tdmpc2}
and train policies for physical robots \citep{wu2023daydreamer,li2025rwm};
sampling-based MPC plans through such models \citep{williams2017mppi}.
Better model fit need not give better control \citep{lambert2020mismatch},
so we test prediction, planning and policy learning separately.

\paragraph{Adaptation to dynamics shift.}
Legged policies are trained with massively parallel simulation and PPO
\citep{rudin2022walk,mittal2023orbit,schulman2017ppo}, made robust by domain
and dynamics randomization
\citep{tobin2017dr,peng2018dynrand,hwangbo2019agile,lee2020terrain}, or
adapted online via latent estimates or meta-learned models
\citep{kumar2021rma,nagabandi2019adapt}. These adapt the policy or the model;
we keep the world model frozen.

\paragraph{Residual and online-adapted models.}
Learned residuals augment analytic simulators and controllers
\citep{ajay2018augmenting,golemo2018neuralaug,shi2019neurallander}, a theme
of learning-based MPC \citep{hewing2020lbmpc}. Closest in mechanism, fixed
learned features with online linear coefficients adapt models in real time
\citep{harrison2018alpaca,oconnell2022neuralfly}, using recursive least
squares \citep{ljung1983recursive}. We apply this to the error of a frozen
neural simulator whose corrected states re-enter its recurrent history.

\paragraph{Koopman operator methods.}
Koopman theory describes nonlinear dynamics by linear operators on
observables \citep{koopman1931hamiltonian,mezic2005spectral,brunton2022modern}.
DMD, DMDc and EDMD estimate them from data
\citep{schmid2010dmd,proctor2016dmdc,williams2015edmd,korda2018convergence};
online DMD and recursive Koopman learning update them
\citep{zhang2019onlinedmd,zhang2025rkl}; deep networks learn the observables
\citep{lusch2018deep,han2020deepkoopman,azencot2020consistent}. Koopman
predictors support MPC and robot control
\citep{korda2018koopman,abraham2019active,bruder2021variable}, including
residual Koopman MPC around an analytic model \citep{narayanan2026rkmpc}.
Our affine predictor is DMDc applied to a world model's error. We claim
neither a new RLS algorithm nor a uniformly superior Koopman representation;
the affine corrector is competitive, so gains should not be attributed to
lifting alone.

\section{Problem and correction model}
\label{sec:method}
\subsection{Frozen-model prediction}
The robot exposes a state $x_t\in\R^{n_x}$ and action $u_t\in\R^{n_u}$.
A pretrained world model predicts
$\hat x_{t+1}=F_\phi(h_t,u_t)$ from the history
$h_t=(x_{t-31:t},u_{t-31:t})$ of the last 32 states and actions.
Its one-step error, computed from measured history in normalized coordinates, is
\begin{equation}
e_{t+1}=x_{t+1}-F_\phi(h_t,u_t).
\label{eq:error}
\end{equation}
The task is to improve an $H$-step forecast under a prescribed action sequence,
while holding $\phi$ fixed. In the quadruped study, $n_x=45$: three coordinates
each for base linear velocity, angular velocity, and projected gravity, and
12 each for joint position, velocity, and torque. Actions are 12 joint-position
targets. Measurements are at 50 Hz.

\subsection{Error-feedback predictor}
We predict the next error using
\begin{equation}
v_t=
\begin{bmatrix}\psi(e_t,x_t)\\u_t\\x_t\\1\end{bmatrix},
\qquad
\hat e_{t+1}=\Theta v_t.
\label{eq:residual}
\end{equation}
The dictionary contains $e_t$ itself. We compare:
\begin{itemize}
\item \textbf{Affine:} $\psi(e,x)=e$.
\item \textbf{Polynomial:} $e$ plus degree-2 monomials of standardized error.
\item \textbf{RBF:} $e$ plus 128 Gaussian features.
\item \textbf{Koopman autoencoder:} $e$ plus learned features trained on source
data with a controlled linear latent-transition objective
\citep{azencot2020consistent}.
\end{itemize}
These are linear readouts of fixed dictionaries, following the
finite-dimensional observable perspective of EDMD
\citep{williams2015edmd}. The autoencoder is frozen during adaptation.
Its features are re-evaluated at every forecast step: the main implementation
updates the error readout rather than propagating all latent coordinates
through a square Koopman matrix. For the affine quadruped corrector,
$v_t\in\R^{103}$ and $\Theta\in\R^{45\times103}$.

\begin{figure}[t]
\centering
\includegraphics[width=0.74\linewidth]{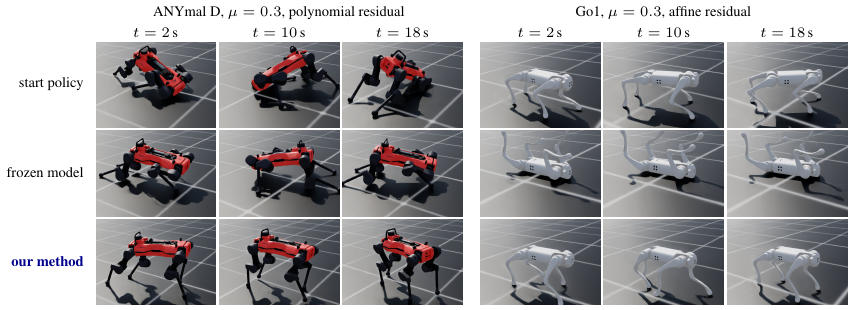}
\caption{Policies on a slippery floor ($\mu=0.3$), one 20\,s episode each at
1\,m/s (fixed selection rule). \emph{Start policy}: trained with PPO in the RWM
pipeline at nominal friction ($\mu=0.8$), deployed zero-shot on the slippery
floor. \emph{Frozen model}: the start policy fine-tuned with PPO on imagined
rollouts of the frozen world model, which still predicts nominal-friction
dynamics. \emph{Our method}: the same, with rollouts corrected online from
errors measured on the slippery floor; deployment runs without the corrector.
Over 2,560 evaluation episodes per method, ours lowers the fall rate by 38\%
(ANYmal) and 23\% (Go1) relative to the frozen model; on Go1 the start policy
still falls less often.}
\label{fig:sim}
\end{figure}

\subsection{Measured updates and imagined rollouts}
A ridge fit on a first batch of measured data initializes $\Theta_0$
(source data for prediction, shifted warm-up data in the policy loop;
Algorithm~\ref{alg:main} in App.~\ref{app:implementation}). Block RLS with exponential
forgetting then updates the readout from measured errors only; predicted
errors are never training targets. During a forecast, the readout is fixed
and the recursion is
\begin{align}
\hat e_{j+1}
&=\operatorname{clip}_{\gamma}
  \bigl(\Theta v(\hat e_j,\tilde x_j,u_j)\bigr),\\
\tilde x_{j+1}
&=F_\phi(\tilde h_j,u_j)+\hat e_{j+1}.
\label{eq:correction}
\end{align}
Rollouts start from measured state, history and error. The corrected
state is appended to $\tilde h_j$, so later predictions depend on it. The norm guard rescales corrections exceeding
$\gamma$, fixed to three times the source residual-norm p99.9.
Contact and termination heads are not corrected.

When hidden features are available, the same RLS estimator can
instead use $v_t=[e_t^\top,q_t^\top,1]^\top$, where $q_t$ is the top
recurrent hidden state, not the input history $h_t$.

\paragraph{Why correction can stop helping.}
The next correction depends on a predicted error and a predicted state.
Consequently, errors in either quantity can influence later corrections.
Clipping limits correction magnitude but does not guarantee accuracy.
This motivates evaluating the complete corrected rollout at the intended
horizon, rather than judging the corrector from one-step error alone.

\section{Quadruped state prediction}
\label{sec:pred}
\subsection{Protocol and metric}
We simulate ANYmal D and Unitree Go1 in Isaac Lab (Fig.~\ref{fig:sim}).
Each robot has one pretrained RWM with two 256-unit GRU layers, trained on its
source policy at nominal physics. Conditions are the source policy, a held-out
policy, friction $\mu=0.5$ and $0.3$, rough terrain with 5 cm height noise, and
slope 0.3. Neither policy nor model receives a height map.

Each condition has 64 parallel environments. The source fit uses environments
0--39. RLS adapts causally on environments 0--51; prediction is scored on
held-out environments 52--63, after a 480-step warm-up. Every fourth window
with at least 50 valid future steps is rolled out for up to 64 steps from measured history using recorded
actions. Only data preceding the anchor may update the corrector, which stays
fixed within the forecast. Thus the main study pools 52 adaptation streams;
it is not a single-robot adaptation-speed experiment.

We report the fraction of squared base-state error removed:
\begin{equation}
G_H=1-\frac{\mathrm{SSE}_{\mathrm{corr}}(1{:}H)}
                 {\mathrm{SSE}_{\mathrm{uncorr}}(1{:}H)}.
\label{eq:gain}
\end{equation}
SSE sums the squared error of nine normalized base coordinates over steps
1 to $H$ and all scored windows. Positive gain is beneficial;
negative gain means correction hurts. Intervals resample the 12 held-out
environments, not individual windows. Ridge strength and forgetting memory
are selected on source validation and a development friction shift
$\mu=0.4$, then frozen. Selection rejects 50-step gain below $-0.10$ or
guard activity at least 1\% on development data.

\begin{table}[t]
\centering\small
\caption{Main affine-RLS prediction results. Brackets are 95\% bootstrap
intervals for $G_{24}$; $G_{50}$ is the fraction of squared
base-state error over steps 1--50 removed (Eq.~\ref{eq:gain}). A fixed source fit is shown to distinguish
source bias correction from target-data adaptation.}
\label{tab:prediction}
\setlength{\tabcolsep}{4pt}
\begin{tabular}{llccc}
\toprule
Robot & Condition & Fixed $G_{24}$ & RLS $G_{24}$ [95\% CI] & RLS $G_{50}$\\
\midrule
ANYmal & source policy & 0.48 & 0.48 [0.38,0.57] & 0.64\\
& held-out policy & 0.47 & 0.51 [0.42,0.58] & 0.62\\
& $\mu=0.5$ & 0.03 & 0.25 [0.15,0.35] & 0.06\\
& $\mu=0.3$ & $-0.12$ & 0.17 [$-0.01$,0.37] & 0.05\\
& rough & 0.02 & 0.04 [0.01,0.08] & $-0.04$\\
& slope & $-0.03$ & $-0.03$ [$-0.24$,0.19] & $-3.15$\\
\midrule
Go1 & source policy & 0.56 & 0.53 [0.47,0.58] & 0.72\\
& held-out policy & 0.03 & 0.44 [0.32,0.52] & 0.49\\
& $\mu=0.5$ & 0.10 & 0.66 [0.57,0.74] & 0.75\\
& $\mu=0.3$ & $-0.24$ & $-0.20$ [$-0.47$,0.40] & $-0.39$\\
& rough & $-0.01$ & 0.04 [$-0.02$,0.11] & $-0.24$\\
& slope & $-0.02$ & 0.48 [0.37,0.54] &  0.00\\
\bottomrule
\end{tabular}
\end{table}

\subsection{Main finding: useful correction depends on shift and horizon}
\begin{figure}[t]
\centering
\includegraphics[width=0.80\linewidth]{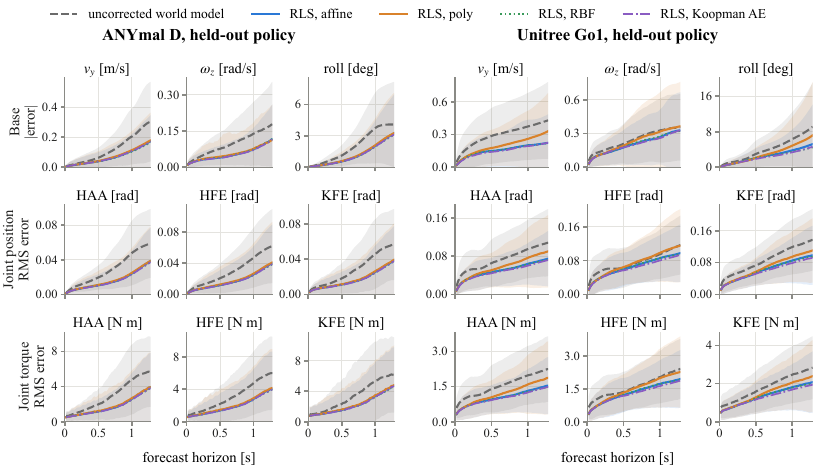}
\caption{State prediction under a held-out policy with a frozen world model on ANYmal~D (left) and Unitree Go1 (right). Mean absolute error of base quantities and RMS error of joint positions and torques per joint type, against forecast horizon, over held-out test windows; bands are one standard deviation across windows.}
\label{fig:teaser}
\end{figure}

Under the held-out policy, affine RLS removes 62\% and 49\% of the squared
base-state error over 50-step forecasts on ANYmal and Go1 (Table~\ref{tab:prediction},
Fig.~\ref{fig:teaser}).
Friction results differ substantially: Go1 at $\mu=0.5$ gains 75\% over
50 steps, while ANYmal's gain at that horizon is only 6\%.
At 24 steps, ANYmal gains 25\% at $\mu=0.5$ and 17\% at $\mu=0.3$,
although the latter interval includes zero.

Terrain changes expose the horizon limit. Gain becomes negative at 17 steps
on Go1 at $\mu=0.3$, 24 on the ANYmal slope, 27 on Go1 rough terrain, and 44
on ANYmal rough terrain. Go1 at $\mu=0.3$ has a favorable median-window error
ratio (0.36), yet a negative pooled $G_{50}$: a small number of large roll
errors dominate the squared-error metric. Reporting only typical windows
would therefore hide an important failure mode.

\begin{figure}[t]
\centering
\includegraphics[width=0.80\linewidth]{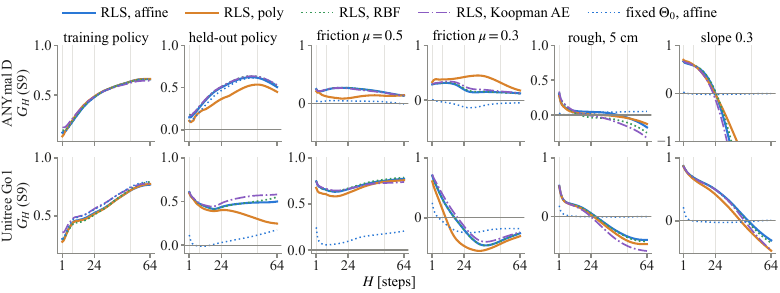}
\caption{Gain $G_H$ (base states) against forecast horizon for the affine,
polynomial, RBF, and Koopman-autoencoder correctors with RLS, and the fixed
affine fit $\Theta_0$; the y-axis is clipped at $-1$. Figs.~\ref{fig:teaser}
and~\ref{fig:horizon} require 64 valid steps and exclude 2--7\% of windows
ending near termination; Table~\ref{tab:prediction} includes those windows
and is the reference for pooled numbers.}
\label{fig:horizon}
\end{figure}

\paragraph{What online adaptation adds.}
The fixed source fit already removes substantial nominal error. On Go1 under
a held-out policy, however, adaptation raises $G_{24}$ from 0.03 to 0.44;
under friction, source fits are weak on both robots.
In stationary conditions, fitting once on initial shifted data often matches
continual RLS within 0.02 in $G_{24}$. Continued updating is better supported
by a sequential-shift test: RLS improves on weights frozen at the switch in
12 of 18 comparisons significantly, and is never significantly worse.
Those switches splice recorded streams, without physical transitions.

\subsection{Representation and model access}
Nonlinear lifting does not consistently outperform affine correction
(Fig.~\ref{fig:horizon}).
The polynomial dictionary improves ANYmal at $\mu=0.3$
($G_{24}=0.37$ versus 0.17), but worsens other conditions.
The Koopman autoencoder improves Go1's held-out-policy $G_{50}$ from 0.49
to 0.57, yet performs worse on terrain at longer horizons. RBF features are
close to affine. These mixed results do not support presenting the
autoencoder as the principal performance contribution.

A low-dimensional diagnostic helps interpret this outcome. Under a Duffing
stiffness shift, nominally trained residual features give $G_{24}=0.51$
for the autoencoder and 0.49 for affine correction. Training the observables
on shifted data yields 0.83; a cubic state polynomial yields 0.91.
The shifted-data encoder is an oracle diagnostic. It shows that adapting
readout coefficients cannot supply information absent from a fixed
dictionary, but does not explain every robot failure.

\begin{table}[t]
\centering\small
\caption{(a)~Model access on representative difficult prediction conditions:
$G_{24}$. Batch fine-tuning uses all adaptation data non-causally and is a
reference, not an online baseline. (b)~First FR3 task: planning predictions on
a shared set of 14,485 decisions with eight candidate plans each. Unsafe
acceptance is the percentage of plans predicted collision-free that collide in
simulator rollouts.}
\label{tab:access}\label{tab:planning}
\setlength{\tabcolsep}{2.2pt}
\begin{tabular}[t]{lcccc}
\multicolumn{5}{l}{(a) Legged prediction}\\
\toprule
& \multicolumn{2}{c}{ANYmal} & \multicolumn{2}{c}{Go1}\\
\cmidrule(lr){2-3}\cmidrule(lr){4-5}
Corrector & $\mu=0.3$ & slope & $\mu=0.3$ & slope\\
\midrule
EMA bias & 0.08 & 0.01 & $-0.02$ & $-0.02$\\
Per-coord.\ AR(1) & 0.14 & 0.13 & 0.21 & 0.31\\
Interface RLS $[e,u,x,1]$ & 0.17 & $-0.03$ & $-0.20$ & 0.48\\
Feature RLS $[e,q,1]$ & 0.36 & 0.59 & 0.47 & 0.75\\
Batch fine-tune all & 0.91 & 0.90 & 0.87 & 0.95\\
\bottomrule
\end{tabular}\hfill
\begin{tabular}[t]{lcc}
\multicolumn{3}{l}{(b) FR3 planning}\\
\toprule
& 0.5\,s pos. & Unsafe\\
Predictor & err.\ [cm] & accept.\ [\%]\\
\midrule
Frozen world model & 2.98 & 7.10\\
EMA bias & 2.06 & 0.67\\
Affine RLS & 1.37 & 0.31\\
Retrained at 3 kg (priv.) & 0.74 & 0.21\\
\bottomrule
\end{tabular}
\end{table}

Hidden-state access improves $G_{24}$ over interface RLS in 11 of 12
robot--condition cells, and yields positive $G_{50}$ in every cell.
Full batch fine-tuning performs best (Table~\ref{tab:access}a), but requires
gradients and future adaptation data. The comparison measures the value of
access; it is not a matched causal or compute-budget comparison.

\paragraph{Error feedback.}
Removing previous error leaves a memoryless state--action correction and loses
the gain at moderate friction and on terrain (App.~\ref{app:ablations}).

\paragraph{Practical checks.}
A horizon-dependent switch compares trailing corrected and uncorrected forecast
errors on adaptation data. Across 20 evaluated cells, no switched $G_{50}$
is significantly negative, while the seven significantly positive cells retain
at least 99.8\% of their gain. This does not guarantee nonnegative test gain:
Go1 at $\mu=0.3$ remains at $-0.39$, with an interval including zero.
Offline sensor-noise and single-stream tests are encouraging but condition
dependent; the latter retains less than half the pooled gain on Go1 under
the held-out policy. These checks are preliminary deployment evidence,
not real-robot validation.

\section{Planning with an unknown payload}
\label{sec:planning}
\paragraph{Setup.}
A simulated Franka FR3 uses joint-impedance control and an MPPI planner with
a 0.5 s horizon. It uses a 3-layer, joint-state input MLP as world model, which is trained on the unloaded
arm then frozen. The first task shuttles a 3 kg payload between free space
and a station above a box, past a cylinder 4--10 cm below the carry; the
second puts B on a cylindrical pedestal and the cylinder 1.5--4 cm below.
The payload is either fixed or attached and released during the episode.
We cross default/half stiffness with 0.1/0.2 s replanning, using 90 episodes
per method and condition. The residual is calibrated at 1.5 kg and then
updated by RLS. Comparisons are a tuned EMA bias and a privileged model
retrained at 3 kg. Simulation pauses during planning, so latency is
not evaluated.

\paragraph{Better predictions change planning judgments.}
The corrected model reduces payload-position error and unsafe acceptance
substantially (Table~\ref{tab:planning}b). This is direct evidence that improved
forecasts can improve a planner's evaluation of candidate actions.

\paragraph{Closed-loop benefit depends on feedback.}
Across both tasks and all 1,440 loaded episodes per method, affine RLS,
EMA bias, and the frozen planner collide in 3, 59, and 397 episodes,
respectively (Table~\ref{tab:app_collisions}). This aggregate spans operating conditions with very different
difficulty. In the first task (Fig.~\ref{fig:app_collisions}) with stiff joints and 0.1 s replanning, the
frozen planner already collides in only 1/90 fixed-load and 4/90 changing-load
episodes; affine RLS has no collisions in either. The frozen planner also
arrives closer, so correction is not uniformly better on task success.

With half stiffness and 0.2\,s replanning, the first-task frozen planner
collides in 86--89\% of episodes. For changing loads in that condition, affine RLS
collides in 1/90 and the tuned bias in 24/90. A faster bias tested post hoc
reduces this to 5/90, not significantly different from the residual, while
tracking about 1.1 cm worse. With fixed loads, both corrections avoid
collisions across the four first-task conditions.

\paragraph{Limits of the planning claim.}
A larger safety margin can suffice with stiff joints. Moreover, across the
first task's 720 loaded episodes, the residual has two collisions, versus
three without online updates and four without error feedback. Those
ablations do not establish that RLS or error feedback is essential for
collision avoidance. Calibration matters: cold-start residuals are weaker,
and correction reduces success on the unloaded arm. The demonstrated benefit
is better model-based prediction and planning under selected controller
conditions, not a general safety guarantee.

\begin{figure}[t]
\centering
\includegraphics[width=\linewidth]{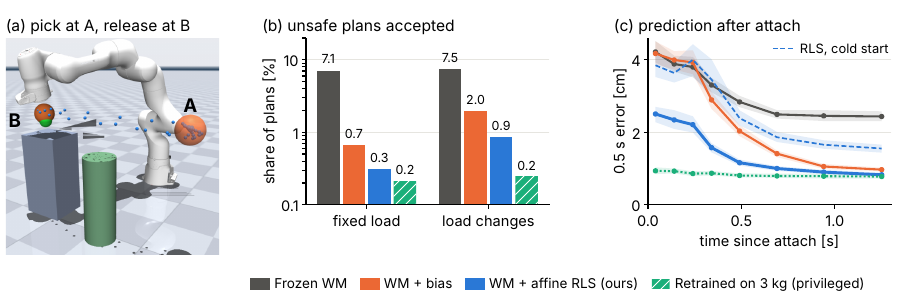}
\caption{Franka FR3 shuttling an unmodelled 3\,kg payload: a 4\,cm ball
fixed 6\,cm beyond the flange, attached or released by switching its mass
between 0.01 and 3\,kg (no grasp is simulated). (a)~A tested
layout of the first task (31.5\,cm cylinder).
(b)~Unsafe plans accepted (Table~\ref{tab:planning}b; log scale) and
(c)~0.5\,s payload-position error after attaching (main condition).
Closed-loop collisions: Fig.~\ref{fig:app_collisions}.}
\label{fig:planning}
\end{figure}

\begin{table}[tb]
\centering\small
\caption{ANYmal final policy return (last checkpoint; App.~\ref{app:downstream}).
Upper block: frozen model, 24-step imagination, five seeds. Lower block:
correction's paired gain over its uncorrected arm in separate sweeps (RLS
memory 30 s in the retraining sweep, else 100 s). Bold: ours.}
\label{tab:policy}
\begin{tabular}{lcc}
\toprule
Method or comparison & $\mu=0.5$ & $\mu=0.3$\\
\midrule
Starting policy & 12.5 & $-8.4$\\
Frozen model + PPO & $8.3\pm1.7$ & $-8.0\pm1.8$\\
Fixed polynomial correction + PPO & $12.3\pm1.3$ & $1.8\pm2.1$\\
RLS polynomial correction + PPO (ours) & \boldmath$17.9\pm 0.7$ & \boldmath$9.3\pm1.7$\\
RLS gain over frozen model & \boldmath$+9.5\pm1.9$ & \boldmath$+17.3\pm3.4$\\
\midrule
RLS gain with model retraining every 50 iterations & \boldmath$-1.7\pm1.3$ & \boldmath$-3.0\pm4.1$\\
RLS gain with frozen model, 64-step imagination & \boldmath$+0.2\pm4.7$ & \boldmath$+4.7\pm4.9$\\
\bottomrule
\end{tabular}
\end{table}

\section{Does correction improve PPO adaptation?}
\label{sec:policy}
\paragraph{Protocol.}
Starting from a nominal-friction policy, each iteration collects
$256\times24$ simulator transitions, adapts the corrector from measured
errors, generates 8,192 imagined branches, and updates the policy using PPO
\citep{schulman2017ppo,janner2019mbpo}. The main imagination horizon is 24
steps and runs last 1,000 iterations. This is iterative model-based
adaptation with additional simulator data, not offline training from a fixed
dataset. World-model weights remain frozen in the correction arm.
ANYmal uses the polynomial residual; Go1 uses affine correction, as its
polynomial and VAE residuals were no better (App.~\ref{app:downstream}).
Intervals: 95\% $t$, five seeds, unless noted.

\paragraph{Correction helps in the frozen, short-imagination setting.}
On ANYmal, final return improves by $+9.5$ and $+17.3$ relative to the
uncorrected frozen model and exceeds the starting policy under both
shifts (Table~\ref{tab:policy}). A fixed correction helps less.
Go1's affine correction gives gains of $+6.6\pm3.7$ and $+7.1\pm5.1$
at $\mu=0.3$ and $0.2$. These results support a policy benefit,
not one from the autoencoder.

\paragraph{Retraining and longer imagination reduce the advantage.}
Updating the world model every 50 iterations improves the uncorrected
ANYmal baseline by $+13.6$ and $+29.5$; correction on top adds no benefit.
With a frozen model and equal imagined-transition budget, extending
imagination from 24 to 64 steps improves the uncorrected policy while
the corrected return stays approximately flat. Its advantage shrinks to
$+0.2$ and $+4.7$, with intervals including zero.

\paragraph{Prediction gains do not guarantee stronger policies.}
The hidden-state residual predicts better offline but does not improve on
the polynomial corrector in the ANYmal policy loop; at $\mu=0.3$ it is less
stable. At nominal friction, even corrected frozen-model training lowers
return from the starting policy's 23.6 to 19.7. Frozen-model policies also
peak early and subsequently degrade. Correction can reduce model bias
without solving policy optimization in imagination.

\section{Conclusion and limitations}
A compact error-feedback model can improve predictions from a frozen world model without
updating its weights. Benefits are substantial under held-out policies and
some friction shifts, depend on model access, and can diminish or reverse at longer prediction horizons. Manipulator planning demonstrates improved decisions and
conditional collision reductions. PPO adaptation improves with frozen RWM
and short imagination, while retraining or longer imagination reduces the
additional value of correction.
 
All robot experiments are simulated. RWM prediction uses one pretrained model
per robot; the main adaptation protocol pools parallel environments, and
sequential shifts are spliced. Sensor-noise evaluation is offline.
Policy experiments cover flat-ground friction shifts with RWM only;
DreamerV3 is tested in prediction only.
Planning uses one arm, a memoryless model, calibration data at a nonzero
payload, and paused simulation. Neither the switch nor the correction
guarantees safety or accuracy. Real-robot validation and
adaptation of the dictionary itself remain future work.

\section*{Use of generative AI}
Generative AI tools were used to assist
with experiment and analysis code, result summaries, tables and figures, and
manuscript drafting and editing.

\bibliography{references_l4dc}

\clearpage
\appendix

\section{Correction implementation}
\label{app:implementation}

Algorithm~\ref{alg:main} summarizes the procedure of Sec.~\ref{sec:method}.

\begin{algorithm}[!htb]
\caption{Online correction of a frozen world model}
\label{alg:main}
\DontPrintSemicolon\SetAlgoNoEnd
\SetKwInOut{Input}{Input}
\SetKwComment{Com}{$\triangleright$\ }{}
\SetCommentSty{textit}
\Input{frozen world model $F_\phi$; frozen dictionary $\psi$; first batch
$(\Phi_0,E_0)$ with $N_0$ rows; ridge $\alpha$; forgetting factor $\lambda$
per block; guard $\gamma$; horizon $H$}
\BlankLine
$S\leftarrow\Phi_0^\top\Phi_0+\alpha N_0 I$,\quad
$R\leftarrow\Phi_0^\top E_0$,\quad
$\Theta\leftarrow(S^{-1}R)^\top$ \Com*[r]{initialize by ridge regression}
\For{each block $k=1,2,\dots$ of measured transitions}{
  \ForEach(\Com*[f]{observe}){robot and step $t$ of the block}{
    $e_{t+1}\leftarrow x_{t+1}-F_\phi(x_{t-31:t},u_{t-31:t})$ \Com*[r]{measured window}
    add the row $v_t^\top=\big[\psi(e_t,x_t)^\top\ u_t^\top\ x_t^\top\ 1\big]$ to $\Phi_k$
    and the row $e_{t+1}^\top$ to $E_k$\;
  }
  $S\leftarrow\lambda S+\Phi_k^\top\Phi_k$,\quad
  $R\leftarrow\lambda R+\Phi_k^\top E_k$,\quad
  $\Theta\leftarrow(S^{-1}R)^\top$ \Com*[r]{adapt, measured errors only}
  \ForEach(\Com*[f]{$\Theta$ held fixed}){forecast issued before the next block}{
    $\tilde x_i\leftarrow x_{t+i}$ for $i=-31,\dots,0$,\quad
    $\hat e_0\leftarrow e_t$ \Com*[r]{anchor on a measured window}
    \For{$j=0,\dots,H-1$}{
      $\hat e_{j+1}\leftarrow\mathrm{clip}_\gamma\big(\Theta\,[\psi(\hat e_j,\tilde x_j);\,u_j;\,\tilde x_j;\,1]\big)$
        \Com*[r]{predict the error, guard}
      $\tilde x_{j+1}\leftarrow F_\phi(\tilde x_{j-31:j},u_{j-31:j})+\hat e_{j+1}$
        \Com*[r]{correct, feed back}
    }
  }
  use the forecasts $\tilde x_{1:H}$: score them (Sec.~\ref{sec:pred}), rank candidate plans
  (Sec.~\ref{sec:planning}) or update the policy by PPO (Sec.~\ref{sec:policy})\;
}
\end{algorithm}

\paragraph{State, normalization, and dictionaries.}
For the quadrupeds, $x_t\in\mathbb{R}^{45}$ contains base linear velocity
(3), angular velocity (3), projected gravity (3), joint positions (12),
joint velocities (12), and joint torques (12).
Actions $u_t\in\mathbb{R}^{12}$ are joint-position targets.
Prediction errors and corrections use the world model's normalized
coordinates; the nine base coordinates define the reported base-state gain.
Neither the policy nor the world model receives a terrain height map.

The affine regressor is $v_t=[e_t^\top,u_t^\top,x_t^\top,1]^\top$, giving
$\Theta\in\mathbb{R}^{45\times103}$.
The polynomial dictionary adds degree-2 error monomials, using all 45 error
coordinates on ANYmal and the nine base-error coordinates on Go1.
Polynomial inputs are clamped at $1.5$ times the source p99.9.
The RBF dictionary adds 128 Gaussian features.
The Koopman autoencoder uses two 128-unit $\tanh$ hidden layers and 64/32
learned features on ANYmal/Go1. Its encoder takes error and state, is trained
on source data with a controlled latent-linearity objective, and stays fixed
during RLS. Learned features are recomputed at every predicted step;
only the linear error readout adapts.

\paragraph{Ridge initialization and recursive updates.}
For measured training pairs $(v_i,e_{i+1})$, write
$V=[v_1,\ldots,v_N]$ and $E=[e_2,\ldots,e_{N+1}]$.
With ridge coefficient $\alpha>0$,
\begin{equation}
\Theta_0=EV^\top(VV^\top+\alpha N I)^{-1}.
\label{eq:app_ridge}
\end{equation}
For clarity, the sequential form of exponentially weighted RLS is
\begin{align}
k_t &=
\frac{P_t v_t}{\lambda+v_t^\top P_t v_t},
&
\Theta_{t+1}
&=\Theta_t+(e_{t+1}-\Theta_t v_t)k_t^\top,
\label{eq:app_rls_theta}\\
P_{t+1}
&=\lambda^{-1}(P_t-k_t v_t^\top P_t),
\label{eq:app_rls_cov}
\end{align}
where $0<\lambda\le1$ and $P_t$ is the inverse-information state.
This sequential form, with one update per control step and
$\lambda=0.995$, is used for the FR3 arm. The quadruped implementation
uses the block form of Algorithm~\ref{alg:main}: one forgetting step per
block of 24 time steps, covering all rows of all adapting robots in that
block, with $\lambda_{\mathrm{block}}=(1-\Delta t/T)^{24}$ for a memory of
$T$ seconds and $\Delta t=0.02$\,s (0.984 for $T=30$\,s, 0.995 for 100\,s,
0.852 for 3\,s). This equals a per-time-step factor $1-\Delta t/T$; the
memories quoted in the paper are these $T$.
Predicted errors are used only during forecasting, never as RLS targets.
For each evaluated forecast, $\Theta$ is fixed at its anchor-time value.

\paragraph{Selection, guard, and causality.}
Quadruped prediction hyperparameters are selected per robot and dictionary
on source validation data and a development shift $\mu=0.4$.
Candidates are rejected if development $G_{50}<-0.10$ or guard activity is
at least 1\%; the selected settings are then fixed.
The guard limits the correction norm to three times the source residual-norm
p99.9. It does not modify contact or termination predictions.
The main prediction protocol updates in 24-step blocks using environments
0--51 and scores environments 52--63 after 480 measured steps.
Only data preceding a forecast anchor can affect its coefficients.
Bootstrap intervals resample held-out environments rather than overlapping
forecast windows.

\section{Essential prediction ablations}
\label{app:ablations}

\paragraph{Target data versus continued adaptation.}
Table~\ref{tab:app_stationary} compares the source-only fit, a fit on the
first 480 steps of shifted data followed by frozen coefficients, and
continual RLS. The conditions show a policy shift, moderate friction, and a
difficult terrain shift on each robot.
A warm-up fit often matches RLS in stationary conditions. The main
prediction gains therefore establish the value of target data more directly
than the necessity of continual updates.

\begin{table}[!htb]
\centering\small
\caption{Stationary-condition ablation: $G_{24}$ of affine correctors.
Source: source-only ridge fit. Warm-up: refit on the initial 480 steps of
the target condition, then freeze. RLS: continued measured-data adaptation.
All methods use the same frozen world model.}
\label{tab:app_stationary}
\setlength{\tabcolsep}{6pt}
\begin{tabular}{llrrr}
\toprule
Robot & Condition & Source & Warm-up & RLS\\
\midrule
ANYmal & Held-out policy & 0.47 & 0.49 & 0.51\\
       & $\mu=0.5$      & 0.03 & 0.26 & 0.25\\
       & Slope 0.3      & $-0.03$ & $-0.17$ & $-0.03$\\
\midrule
Go1    & Held-out policy & 0.03 & 0.42 & 0.44\\
       & $\mu=0.5$       & 0.10 & 0.66 & 0.66\\
       & Slope 0.3       & $-0.02$ & 0.48 & 0.48\\
\bottomrule
\end{tabular}
\end{table}

\paragraph{Continual updates after a change.}
The sequential test concatenates 9.6 s of one condition with a second
condition. Table~\ref{tab:app_switch} reports the later evaluation bin for
two switches on both robots, including a failure.
Across the full test, RLS leads coefficients frozen at the switch
significantly in 12 of 18 comparisons and is never significantly worse.
These are spliced streams without a physical transition transient, and the
main adaptation stream pools parallel environments.

\begin{table}[!htb]
\centering\small
\caption{Sequential-shift ablation: $G_{24}$ for anchors at least 10 s after
the switch. Frozen: adapt on the first condition, then freeze.
Brackets are 95\% environment-bootstrap intervals for continual RLS.
A negative RLS gain remains on Go1 at severe friction.}
\label{tab:app_switch}
\setlength{\tabcolsep}{4pt}
\begin{tabular}{llrr}
\toprule
Robot & Condition switch & Frozen & Continual RLS [95\% CI]\\
\midrule
ANYmal & Nominal $\to\mu=0.3$ & $-0.13$ & 0.21 [0.05,0.38]\\
       & Held-out policy $\to\mu=0.5$ & 0.05 & 0.26 [0.16,0.36]\\
Go1    & Nominal $\to\mu=0.3$ & $-0.34$ & $-0.16$ [$-0.46$,0.39]\\
       & Held-out policy $\to\mu=0.5$ & $-0.29$ & 0.69 [0.61,0.76]\\
\bottomrule
\end{tabular}
\end{table}

\paragraph{Previous-error feedback.}
Removing $e_t$ leaves a memoryless affine regressor $[u_t,x_t,1]$.
On ANYmal this decreases $G_{24}$ by 0.18 at $\mu=0.5$ and by 3.70 on the
slope relative to the full affine residual; the slope's $G_{50}$ becomes
$-22.8$. This ablation supports retaining measured/predicted error as an
input. It does not imply that every benefit of the corrector requires
continual adaptation, or that improved one-step accuracy guarantees a
better long forecast.

\section{DreamerV3: a second world-model family}
\label{app:dreamer}

\paragraph{Setup.}
We repeated the quadruped prediction study with DreamerV3
\citep{hafner2023dreamerv3}, trained with three seeds per robot. The
corrector, conditions, metric and selection rule are those of
Sec.~\ref{sec:pred}. The corrected decoded state is re-encoded into the
latent recurrence, so the correction re-enters the model as with RWM.
For comparison, an output-only variant adds the correction to the decoded
prediction while the latent rolls on uncorrected. As a reference with the
same training data, an RWM GRU (F32) was trained on the data used for
DreamerV3.

\paragraph{Results.}
With re-encoding, the affine corrector gains at 24 steps on the training
policy, the held-out policy and $\mu=0.5$ on both robots, and on ANYmal at
$\mu=0.3$ ($G_{24}=0.13$--$0.82$; Table~\ref{tab:dreamer}). Output-only
correction is nearly inert ($G_{24}$ between $-0.08$ and $0.19$): the
correction must enter the recurrent state. On contact-changing shifts,
DreamerV3's gain turns negative earlier than RWM's, and beyond about 24
steps the fixed source fit beats the adapted corrector.

\paragraph{Caveats.}
Uncorrected DreamerV3 has 1.3--6.8 times the error of the F32 GRU and remains
less accurate after correction, so part of its gain is bias removal from a
weaker model. On ANYmal no setting met the guard-rate selection rule: the
guard was active on 1.8--8.5\% of development steps, against the 1\% limit,
for every affine setting and seed (the 50-step rule was met). We report the
highest-scoring setting (affine, $\alpha=0.1$, 30\,s memory), whose test guard
rate reaches 9.9\% at $\mu=0.3$, 5.0\% on the slope and 1.7\% at $\mu=0.5$;
these ANYmal numbers therefore rely on the guard. The spread over seeds is as
large as the gaps between dictionaries. These results show that the feedback
principle carries over to a second model family; they do not establish equal
performance across architectures.

\begin{table}[!htb]
\centering\footnotesize
\caption{DreamerV3 state prediction, $G_{24}/G_{50}$ (base states). DreamerV3
rows: mean over three seeds, corrected state re-encoded into the latent, RLS
unless noted. Fixed $\Theta_0$: source fit without RLS. Output-only:
correction added to the decoded prediction (seed 0). F32: an RWM GRU trained
on the same data as DreamerV3 (one model). The spread over seeds reaches 0.46
on ANYmal and 0.79 on Go1 in $G_{24}$.}
\label{tab:dreamer}
\setlength{\tabcolsep}{2.5pt}
\begin{tabular}{llcccccc}
\toprule
& Corrector & training & held-out & $\mu=0.5$ & $\mu=0.3$ & rough & slope\\
\midrule
ANYmal
& affine & 0.27/0.22 & 0.13/$-$0.16 & 0.20/$-$0.05 & 0.37/0.26 & $-$0.27/$-$0.78 & $-$0.87/$-$1.61\\
& polynomial & 0.24/0.28 & 0.28/0.13 & 0.41/0.29 & 0.54/0.41 & $-$0.12/$-$0.36 & $-$0.24/$-$0.90\\
& RBF & 0.26/0.23 & 0.18/$-$0.14 & 0.21/0.00 & 0.38/0.27 & $-$0.21/$-$0.67 & $-$0.85/$-$1.59\\
& Koopman AE & 0.39/0.36 & 0.26/$-$0.11 & 0.31/0.10 & 0.41/0.23 & $-$0.10/$-$0.47 & $-$0.66/$-$1.66\\
& fixed $\Theta_0$ & 0.26/0.22 & 0.11/0.05 & 0.07/0.09 & 0.04/0.07 & 0.10/0.09 & 0.03/0.04\\
& output-only & 0.03/0.01 & 0.05/0.00 & 0.07/0.00 & 0.07/$-$0.03 & $-$0.03/$-$0.02 & 0.08/$-$0.05\\
& F32 GRU, affine & 0.06/0.04 & 0.31/0.35 & 0.37/0.28 & 0.38/$-$0.18 & 0.08/0.01 & 0.26/$-$3.88\\
\midrule
Go1
& affine & 0.34/0.33 & 0.82/0.79 & 0.42/0.40 & $-$0.16/$-$0.19 & $-$0.34/$-$0.80 & $-$0.03/$-$0.39\\
& polynomial & 0.31/0.31 & 0.86/0.85 & 0.45/0.48 & $-$0.20/$-$0.33 & $-$0.23/$-$0.57 & $-$0.07/$-$0.64\\
& RBF & 0.42/0.43 & 0.87/0.88 & 0.48/0.52 & $-$0.24/$-$0.37 & $-$0.35/$-$0.79 & 0.01/$-$0.36\\
& Koopman AE & 0.45/0.42 & 0.86/0.86 & 0.46/0.46 & $-$0.11/$-$0.16 & $-$0.31/$-$0.68 & 0.00/$-$0.45\\
& fixed $\Theta_0$ & 0.36/0.37 & $-$0.02/0.21 & 0.21/0.27 & $-$0.25/0.03 & 0.17/0.15 & 0.11/0.15\\
& output-only & 0.06/0.01 & 0.11/0.02 & 0.10/0.05 & 0.04/$-$0.07 & $-$0.08/$-$0.11 & 0.19/0.10\\
& F32 GRU, affine & 0.14/0.16 & 0.68/0.80 & 0.45/0.45 & 0.27/0.06 & 0.14/$-$0.15 & 0.60/0.15\\
\bottomrule
\end{tabular}
\end{table}

\begin{figure}[!htb]
\centering
\includegraphics[width=1.0\linewidth]{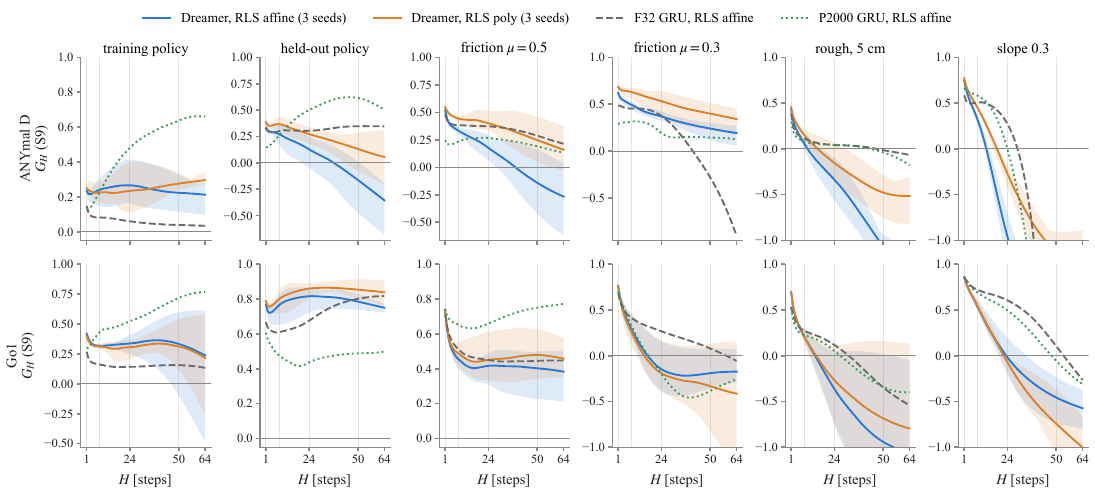}
\caption{Prediction gain $G_H$ against horizon for DreamerV3 (seed mean,
min--max band over three seeds), the F32 GRU and the main RWM model. The
y-axis is clipped at $-1$.}
\label{fig:dreamer}
\end{figure}

\FloatBarrier
\section{Downstream evaluation details}
\label{app:downstream}

\subsection{Franka planning}
The first FR3 task holds station A for 0.4 s, then tracks B, A, and B for
1.4 s each. B is 1.5--4 cm above a box, and a cylinder (5--33 cm tall)
stands between the stations 4--10 cm below a straight carry. Every
first-task collision is the payload on the box.
The 3 kg payload is either attached throughout or attached/released at
the stations, 0.06--0.34 s before departure.
Each operating condition uses 30 layouts and three world-model seeds,
giving 90 episodes per method. Joint stiffness (default/half) and
replanning interval (0.1/0.2 s) are crossed.

The reported RLS corrector starts from a ridge fit on 4,600 calibration
samples at 1.5 kg, with separate calibration layouts for each world-model
seed and stiffness; online adaptation uses $P_0=0.01I$ and $\lambda=0.995$.
The EMA bias uses $\beta=0.95$, selected by 0.5 s prediction error on 20
development layouts at 2 kg without obstacles.
A faster bias ($\beta=0.5$) and safety-margin sweeps outside the main
condition are post-hoc checks.

Success requires no collision and all three arrivals within 4 cm, with
arrival measured over the final 0.1 s before the next event or episode end.
The initially declared 2 cm criterion was revised after 34 test episodes
revealed nominal tracking offsets, using a development-layout rule.
This revision limits interpretation of the success metric; collision counts
do not depend on the arrival tolerance.
Planning pauses simulation (approximately 0.41/0.83 s computation per replan
for 0.1/0.2 s replanning), so the study does not establish real-time operation.
The privileged model retrained at 3 kg is mismatched when the load is released.

\begin{figure}[!htb]
\centering
\includegraphics[width=\linewidth]{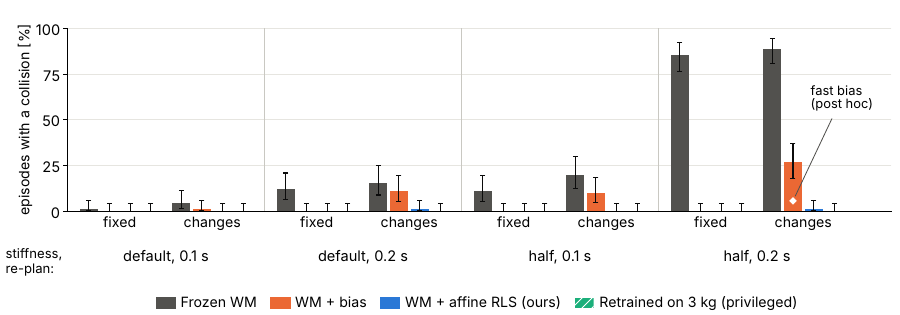}
\caption{First FR3 task: share of loaded episodes with a collision in the four
operating conditions (90 episodes per bar; exact 95\% binomial intervals;
hollow marker: the faster bias, $\beta=0.5$, tested post hoc). Every collision
is the payload on the box under B.}
\label{fig:app_collisions}
\end{figure}

The second task replaces the box under B with a cylindrical pedestal and
places the cylinder 1.5--4\,cm below the unloaded carry path; layouts,
world models and seeds are those of the first task.
Fig.~\ref{fig:app_collisions} shows the first task's closed-loop collisions by
condition, and Table~\ref{tab:app_collisions} lists the collisions behind the pooled counts
of Sec.~\ref{sec:planning}. With no load, no planner collides in either task.

\begin{table}[!htb]
\centering\small
\caption{Closed-loop collisions of loaded episodes (out of 90 per cell) for
the frozen world model / EMA bias / affine RLS. Totals over all 1,440 loaded
episodes per method: 397 / 59 / 3.}
\label{tab:app_collisions}
\setlength{\tabcolsep}{5pt}
\begin{tabular}{llcc}
\toprule
Stiffness, replanning & Load & First task & Second task\\
\midrule
default, 0.1\,s & fixed & 1 / 0 / 0 & 0 / 0 / 0\\
                & changes & 4 / 1 / 0 & 0 / 0 / 0\\
default, 0.2\,s & fixed & 11 / 0 / 0 & 5 / 0 / 0\\
                & changes & 14 / 10 / 1 & 6 / 1 / 0\\
half, 0.1\,s & fixed & 10 / 0 / 0 & 5 / 0 / 0\\
             & changes & 18 / 9 / 0 & 10 / 1 / 0\\
half, 0.2\,s & fixed & 77 / 0 / 0 & 78 / 0 / 0\\
             & changes & 80 / 24 / 1 & 78 / 13 / 1\\
\midrule
Total & & 215 / 44 / 2 & 182 / 15 / 1\\
\bottomrule
\end{tabular}
\end{table}

\subsection{PPO adaptation}
The nominal policy initializes every run. Each iteration collects simulator
transitions, updates the corrector from measured errors, generates imagined
branches, and updates PPO. World-model weights remain frozen in the
correction arm; the retraining arms update those weights separately.
Final return is measured on each run's last checkpoint, after the 1,000
adaptation iterations, at the shifted friction: the deterministic policy
(no observation noise) runs one 20\,s episode on each of 512 robots, the
return is the reward summed over that episode (a fall ends it early), and
the mean over the 512 robots is the run's final return. The starting policy
is evaluated the same way. Final return is reported with 95\% $t$-intervals
over seeds.
The main frozen-model and 64-step comparisons use five seeds;
the intermediate 48-step horizon uses three.
No failed run is replaced.

On Go1 the frozen-model study also ran polynomial and VAE residuals
(Table~\ref{tab:app_go1}). The polynomial residual is at or above affine at
$\mu=0.3$ but unstable at $\mu=0.2$, where one seed collapses; the VAE
residual is not better than the frozen model at $\mu=0.3$. Only the affine
residual improves on the frozen model in every seed at both shifts, so the
main text reports it.

\begin{table}[!htb]
\centering\small
\caption{Go1 final return with a frozen world model and 24-step imagination
(mean $\pm$ 95\% $t$-interval; five seeds under shift, three at nominal
friction).}
\label{tab:app_go1}
\setlength{\tabcolsep}{6pt}
\begin{tabular}{lccc}
\toprule
Method & $\mu=0.3$ & $\mu=0.2$ & nominal\\
\midrule
Starting policy & 19.2 & 3.7 & 35.7\\
Frozen model + PPO & $14.8\pm2.1$ & $9.7\pm5.1$ & $21.4\pm9.8$\\
Affine RLS correction + PPO & $21.4\pm3.2$ & $16.8\pm3.1$ & $27.4\pm4.0$\\
Polynomial RLS correction + PPO & $23.9\pm5.2$ & $10.1\pm17.3$ & $28.6\pm5.7$\\
VAE RLS correction + PPO & $13.3\pm8.9$ & $14.2\pm8.1$ & $27.2\pm1.8$\\
\bottomrule
\end{tabular}
\end{table}

\begin{table}[!htb]
\centering\small
\caption{Core policy-adaptation settings. Residual memory differs between
the main ANYmal comparison and the world-model-update-period sweep;
their frozen-model reference points should not be interchanged.}
\label{tab:app_ppo}
\setlength{\tabcolsep}{6pt}
\begin{tabular}{ll}
\toprule
Parameter & Value\\
\midrule
Simulator transitions per iteration & $256\times24=6{,}144$\\
Imagined branches; default horizon & $8{,}192$; 24 steps\\
Anchor history; replay length per environment & 32; 1,000 steps\\
Warm-up; total iterations & 20; 1,000\\
PPO epochs; minibatches; KL target & 5; 4; 0.01\\
Discount; GAE parameter; PPO clip & 0.99; 0.95; 0.2\\
Entropy coefficient; actor/critic hidden layers & 0.005; $3\times128$\\
ANYmal polynomial RLS memory: main / period sweep & 100 s / 30 s\\
\bottomrule
\end{tabular}
\end{table}

\FloatBarrier
For the imagination-horizon comparison, the total imagined transitions per
update remain fixed at 196,608; branch count therefore decreases as the
horizon grows. Improved corrected-model return is compared with both the
starting policy and PPO using an uncorrected frozen model.
The nominal-friction result and the model-retraining comparison remain
necessary qualifications: correction does not uniformly improve the starting
policy and adds little once the world model is retrained.

\end{document}